\documentclass[11pt]{article}

\usepackage[preprint]{acl}
\usepackage{microtype}
\usepackage{iftex}
\ifPDFTeX
  \usepackage[T1]{fontenc}
  \usepackage[english]{babel}
  \usepackage{lmodern}
  \usepackage{tgtermes}
  \pdfmapfile{+qtm.map}
\else
  \usepackage[english,bidi=default]{babel}
  \usepackage{fontspec}
\fi

\usepackage{amsmath,amssymb,amsthm}
\usepackage{mathtools}
\usepackage{booktabs}
\usepackage{multirow}
\usepackage{array}
\usepackage{graphicx}
\usepackage{float}

\newtheorem{proposition}{Proposition}

\newcommand{\BEL}{\mathrm{BEL}^{*}}
\newcommand{\ETV}{\mathrm{ETV}^{*}}

\title{Feeling Better Is Not Relating Better: Dynamic Working-Alliance Evaluation for Multi-Turn Emotional Support}

\author{%
  Haobo Liang\textsuperscript{1},
  Wencan Zhang\textsuperscript{2},
  Changsheng Ma\textsuperscript{1},
  Mingwen Zhang\textsuperscript{1},\\
  \bfseries Yihao Qin\textsuperscript{1},
  Yongfeng Tao\textsuperscript{1},
  Kun Qiao\textsuperscript{3,4},
  Minqiang Yang\textsuperscript{1,*}\\[3pt]
  \textnormal{\normalsize\textsuperscript{1}\,School of Information Science and Engineering, Lanzhou University, Lanzhou, China}\\
  \textnormal{\normalsize\textsuperscript{2}\,Department of Computer Science, National University of Singapore, Singapore}\\
  \textnormal{\normalsize\textsuperscript{3}\,School of Basic Medical Sciences, Lanzhou University, Lanzhou, China}\\
  \textnormal{\normalsize\textsuperscript{4}\,School of Psychology, Northwest Normal University, Lanzhou, China}\\[2pt]
  \textnormal{\small\textsuperscript{*}\,Corresponding author}
}

\begin{document}

\maketitle

\begin{abstract}
Emotional support enables systems to understand and respond appropriately to human emotions in applications such as psychological counseling and role-playing. However, existing evaluations of large language models (LLMs) remain confined to static dialogues or track only surface emotional valence, failing to capture how relationships evolve over long-term interactions. To address this limitation, we introduce a trajectory-based evaluation paradigm centered on the working alliance: emotional bond ($B$) and task collaboration ($C$). Specifically, we propose \textbf{RelTrajEval} to evaluate working-alliance formation, rupture, and repair across multi-turn dialogues. Based on this framework, we define five sets of trajectory metrics covering baseline relational level, trajectory velocity, centroid position, recovery deficit, and survival recovery. We also develop an ODE-based early trajectory forecasting model that generalizes to unseen supporters. Evaluations across 11 models, 112 scenarios, and 1,232 dialogues reveal systematic failures invisible to affect metrics and pronounced cross-client drift in valence scores. Overall, \textbf{RelTrajEval} characterizes long-term relational evolution and yields more stable cross-client alliance-level rankings than valence-based evaluation.

\end{abstract}

\section{Introduction}

\begin{figure}[t]
\centering
\includegraphics[width=\linewidth]{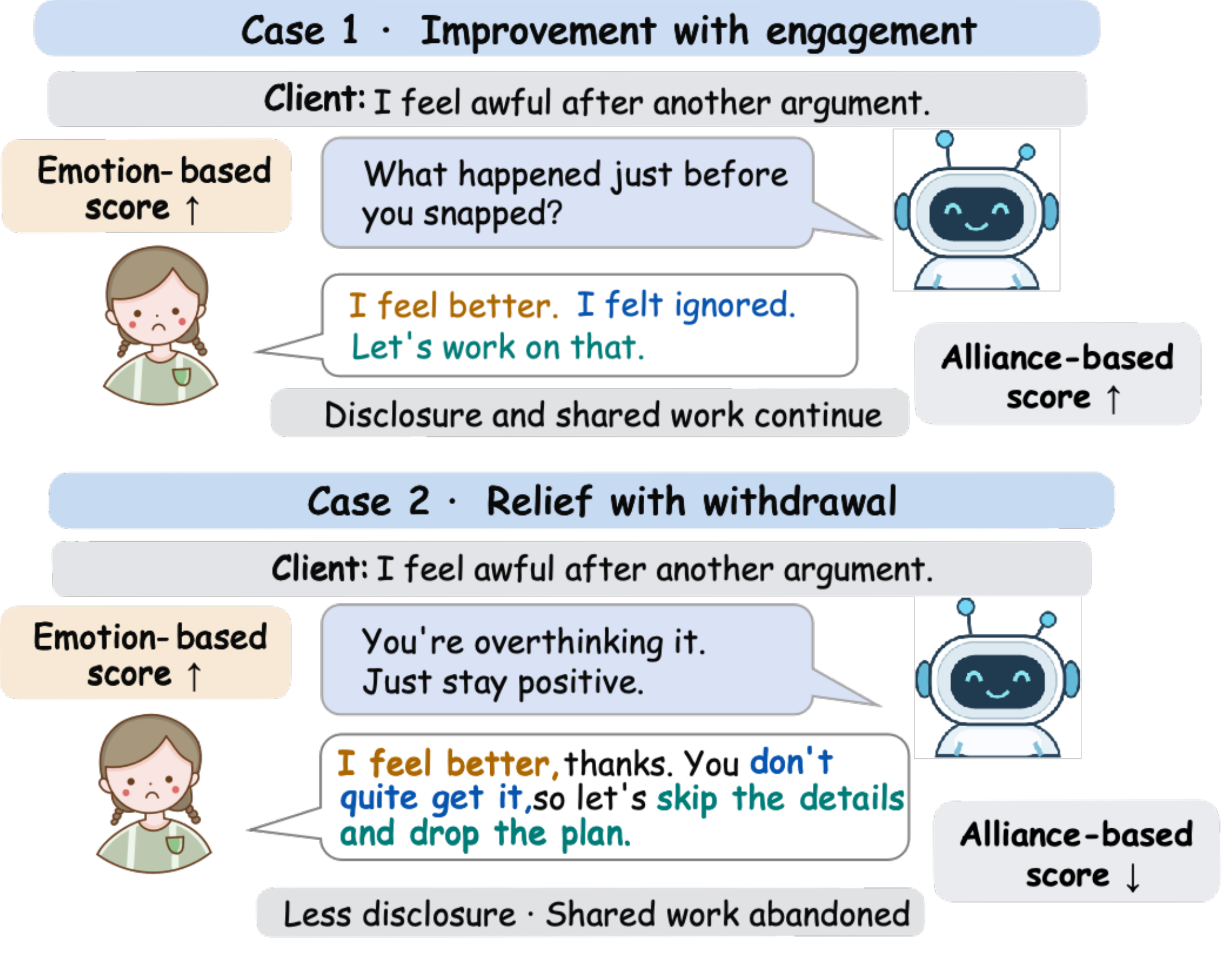}
\caption{Motivating example: feeling better $\neq$ relating better. \textbf{Case~1 (engagement):} probing the trigger deepens disclosure and shared work, lifting valence $V$, bond $B$, and collaboration $C$ together. \textbf{Case~2 (withdrawal):} dismissive reassurance raises $V$ while the client withdraws and abandons the plan, eroding $B$ and $C$. Affect-only metrics reward both alike.}
\label{fig:motivation}
\end{figure}

In emotional support, an appeasing reply can offer immediate comfort without building a genuine helping relationship. In interpersonal advice experiments, users preferred and trusted agreeable AI more, yet became less willing to repair real-world conflicts \citep{cheng2026sycophantic}. Existing evaluation methods, however, still focus primarily on whether user emotional valence ($V$) improves \citep{tan2026etrajeval}. This creates a fundamental construct mismatch: as Figure~\ref{fig:motivation} illustrates, dismissive reassurance can lift surface valence even as the client withdraws and abandons collaboration, causing affect-only metrics to reward relational failure.

Clinical psychology offers a principled alternative foundation: the \emph{working alliance}. Rather than equating effective support with momentary mood elevation, \citet{bordin1979generalizability} defines the working alliance as a purposeful, co-constructed relationship comprising an \textbf{emotional bond} (mutual trust, acceptance, and feeling understood) alongside agreement on \textbf{goals} and \textbf{tasks}. For repeated turn-by-turn observation, goal and task alignment naturally consolidate into \textbf{task collaboration} ($C$) paired with \textbf{emotional bond} ($B$) \citep{falkenstrom2015development}. Meta-analytic evidence across diverse psychotherapy traditions establishes this dyadic alliance as one of the most robust predictors of long-term outcomes \citep{fluckiger2018alliance}. Crucially, the alliance is not static but unfolds dynamically through withdrawal or confrontation ruptures, whose timely repair strongly predicts therapeutic success \citep{eubanks2018alliance,eubanks2019rupture,babl2026alliance}. Re-anchoring evaluation from transient surface valence ($V$) to dynamic working-alliance trajectories $(B,C)$ is therefore essential for multi-turn emotional support.

Operationalizing this relational paradigm exposes two main limitations in existing evaluation methods. \textbf{(a) Biased evaluation constructs:} Most evaluations remain confined to model-side response quality or surface user valence, failing to anchor assessment in the working-alliance dimensions that drive long-term effectiveness. \textbf{(b) Insufficient dynamic measurement mechanisms:} Current benchmarks are largely restricted to static dialogues and struggle to capture alliance ruptures, unfinished repairs, and early risks during long-term, high-stress interactions. Even when user simulation is introduced, supporter rankings drift substantially across simulated clients \citep{heo-etal-2026-stress}, undermining cross-benchmark reliability.

\begin{figure*}[t]
\centering
\includegraphics[width=0.7\textwidth]{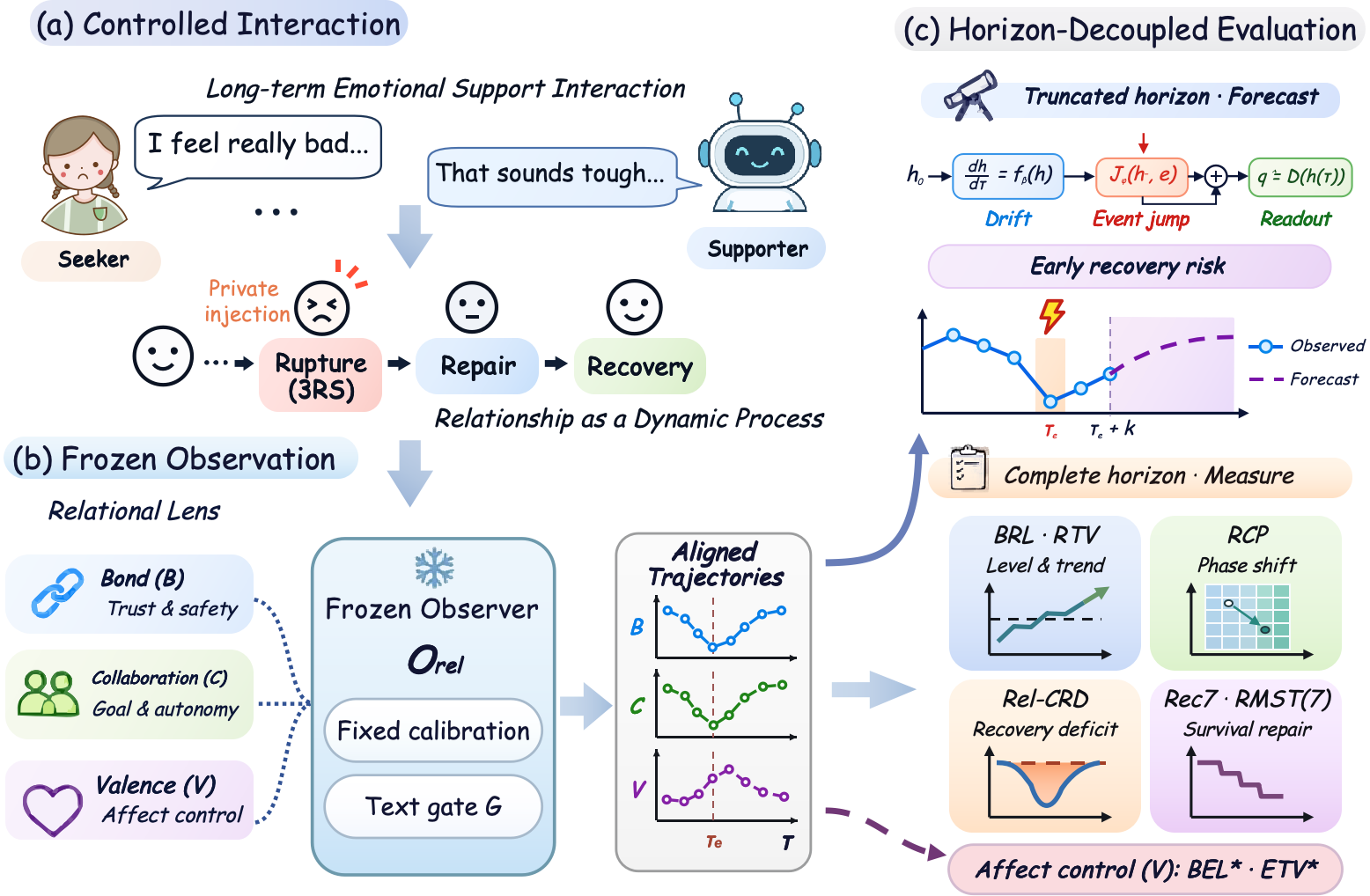}
\caption{Overview of RelTrajEval. \textbf{(a) Controlled interaction:} 30-turn dialogues on Aligned112 (112 scenarios) with 0, 1, or 3 client-only 3RS-inspired stressors. \textbf{(b) Frozen observation:} A frozen observer tracks calibrated bond ($B$) and collaboration ($C$), with raw valence ($V$) as the affect control. \textbf{(c) Horizon-decoupled evaluation:} Five metric groups score complete trajectories (\S3.3), while a text-blind Jump-ODE forecasts 7-turn recovery deficit and confirmation at early cutoffs ($k\in\{0,1,2\}$) for unseen supporters.}
\label{fig:overview}
\end{figure*}

To our knowledge, \textbf{RelTrajEval} is the first trajectory-based evaluation paradigm anchored on the working alliance rather than surface affect. Instantiated on \textbf{Aligned112} (Figure~\ref{fig:overview}; 11 models, 112 frozen scenarios, and 1,232 thirty-turn dialogues), it directly addresses both limitations while retaining $V$ as a same-pool control. Using information-asymmetric rupture perturbations visible only to the client simulator, the framework stress-tests alliance resilience on a consistent scale. Crucially, it decouples measurement by observation horizon. On complete horizons, five groups of trajectory and survival metrics assess alliance building, calm-phase progression, phase-space shifts, and post-rupture repair reliability, speed, and deficit. On truncated horizons, a text-blind, pure-latent Jump-ODE forecasts subsequent recovery trajectories from early dynamics alone and generalizes directly to unseen supporter models. Guided by this framework, we investigate three research questions: \textbf{RQ1}, why working alliance exposes failures invisible to affect metrics; \textbf{RQ2}, how helping relationships scale, rupture, and recover across models; and \textbf{RQ3}, whether recovery outcomes can be reliably forecast before repair finishes. Our main contributions are as follows:

%\caption{Overview of RelTrajEval. \textbf{(a) Controlled interaction.} Aligned112 contains 112 scenarios with 30 turns per dialogue. The protocol schedules zero, one, or three 3RS-inspired stressors visible only to the client simulator. \textbf{(b) Frozen observation.} The observer estimates bond ($B$), collaboration ($C$), and valence ($V$) at each turn. Calibrated bond and collaboration scores track working alliance, and raw valence serves as the affect control. \textbf{(c) Evaluation by observation horizon.} Five groups of metrics measure alliance level, calm-phase change, phase-space shifts, repair reliability and speed, and recovery deficit from complete trajectories (\S3.3). At early cutoffs ($k\in\{0,1,2\}$), a text-blind Jump-ODE forecasts the 7-turn recovery deficit and whether repair will be confirmed within seven turns for unseen supporters.}

\begin{itemize}
    \item \textbf{A working-alliance evaluation paradigm.} We propose \textbf{RelTrajEval}, anchoring multi-turn support evaluation on bond ($B$) and collaboration ($C$) under controlled rupture perturbations.
    \item \textbf{Horizon-decoupled metrics and forecasting.} We define five metric groups for complete trajectories---proving trajectory integrals avoid local non-identifiability (Proposition~1)---and a text-blind Jump-ODE for truncated recovery forecasting on unseen supporters.
    \item \textbf{Empirical findings and audits.} Across 11 models on \textbf{Aligned112}, alliance trajectories expose ranking inversions, same-affect divergence, bond erosion, and asymmetric collaboration drops, verified by matched-raw, floor, cross-client, and human audits.
\end{itemize}
\section{Related Work}

\subsection{ESC Systems and Psychological Benchmarks}

Emotional support conversation (ESC) research began with static, strategy-driven corpora such as ESConv \citep{liu-etal-2021-towards}, while counseling benchmarks like CACTUS \citep{lee-etal-2024-cactus} and PATIENT-$\Psi$ \citep{wang-etal-2024-patient} introduced cognitive-behavioral therapy (CBT) scaffolds and client simulation for multi-turn interaction. Recent studies confront the limits of shallow comfort and generic reasoning: \citet{kim-etal-2025-dialogue} pursue deep cognitive change via two-stage value reinforcement, focusing on generative training rather than trajectory evaluation; EVA and EVAEval \citep{son2026eva} expose mechanical solution-giving that neglects emotional validation yet remain at the strategy-compliance level; and MultiSenseEval \citep{chandra2026reasoning} documents significant multi-turn degradation among strong reasoning models. Together, these works highlight long-horizon weaknesses but lack a unified relational coordinate system decoupling emotional bond erosion from task-oriented collaboration.

\subsection{Dynamic Simulation and Trajectory Evaluation}

Interactive benchmarks vary seeker behavior to stress-test supporters \citep{heo-etal-2026-stress,yang-etal-2026-seekers} or use scripted probes to assess counseling competencies \citep{chen-etal-2026-psychepass}. SAGE tracks a simulated user's evolving emotions and thoughts \citep{zhang2026sentient}, while ETrajEval uses first-order Markov transitions and emotional disturbances to evaluate valence trajectories \citep{tan2026etrajeval}. Recent work also examines alliance ruptures through adversarial simulations and clinician-rated scripted cases \citep{chandra2026therapyprobe,lee2026ruptures}. However, these studies focus on adversarial probing or scripted case ratings rather than aligning $(B,C,V)$ on the same multi-turn trajectory pool under controlled asymmetric perturbations with recovery metrics that account for unfinished repairs.

\subsection{Working Alliance and Continuous-Time Dynamics}

Alliance ruptures and their repair are associated with psychotherapy outcomes \citep{eubanks2018alliance,babl2026alliance}. NLP work has quantified alliance in text-based and simulated counseling \citep{li-etal-2024-understanding-therapeutic,wang2026carebench}, estimated it turn by turn \citep{lin2025compass}, and tracked alliance and affect across sessions \citep{wang-etal-2026-psychological}. RelTrajEval aligns $B$, $C$, and $V$ on the same within-session trajectories and measures recovery after scheduled perturbations. Kaplan--Meier estimation and restricted mean recovery time (RMST) accommodate right-censored recovery times \citep{kaplan1958nonparametric,royston2013restricted}. Neural and latent ODEs model continuous evolution \citep{chen2018neural,rubanova2019latent}, and jump models add discrete state updates \citep{jia2019neural,herrera2021neuraljump}. We prove gauge non-identifiability of text-conditioned additive splits (Proposition~1) and decouple retrospective scoring from text-blind Jump-ODE forecasting.

\section{The RelTrajEval Framework}

RelTrajEval comprises three stages (Figure~\ref{fig:overview}): a controlled interaction protocol with a frozen observer (\S3.1), continuous-time latent Jump-ODE dynamics (\S3.2), and horizon-decoupled evaluation metrics (\S3.3).

\subsection{Interaction Protocol and Observer}

We formalize emotional-support dialogue as a $T=30$-turn dyadic process projecting each turn into a bounded observation space $\mathbf{s}_t = (B_t, C_t, V_t) \in [0,1]^3$. Primary relational coordinates $\mathbf{q}_t = (B_t, C_t)$ track emotional bond ($B_t$) and collaboration ($C_t$, integrating task and goal agreement; \citealt{falkenstrom2015development}), while valence $V_t$ is retained solely as a same-pool secondary control readout for paradigm-level end-to-end comparison against ETrajEval's affect operationalization.

\textbf{Rupture perturbations.} On Aligned112, we construct three perturbation regimes inspired by the Rupture Resolution Rating System (3RS; \citealt{eubanks2019rupture,eis2026capturing})---none, single ($\tau_e=16$), and triple ($\tau_e \in \{8, 16, 23\}$). Rupture scripts follow strict information-asymmetric injection into the client simulator's context only, forcing supporters to detect and repair cracks solely from dialogue cues (details in Appendix~A.1).

\textbf{Relational observer.} To prevent cross-model scale drift, all dialogues are decoded by an operationalized proxy observer $\mathcal{O}_{\text{rel}}$ built on a frozen Skywork-Reward-V2-Llama-3.1-8B backbone \citep{liu2026skyworkrewardv2}. Each axis is extracted via construct-specific dyadic prompts ($B$/$C$ forbid affect or writing quality as relational evidence; $V$ uses ETrajEval's affect template) by averaging 8 prior-conditioned candidate-pair reward contrasts, then mapped through strictly monotonic, uniformly frozen per-axis logit-affine calibrators fitted on 306 human-annotated reference samples. Paired with text gate $\mathcal{G}$, $\mathcal{O}_{\text{rel}}$ achieves 99.8\% joint valid adjacent-edge coverage on Aligned112, 87.5\% direction discrimination accuracy, and clean cross-axis separation on 50 counterfactual probes (Appendix~A.2--A.3).

\subsection{Latent Jump-ODE Dynamics}

Discrete stationary statistics cannot extrapolate unobserved recovery when repair windows are truncated (e.g., late-dialogue ruptures or early cutoffs $k \in \{0,1,2\}$). We therefore embed trajectories into a continuous latent manifold $\mathbf{h}(\tau) \in \mathbb{R}^d$ (in continuous turn time $\tau$) via an event-triggered pure-latent Jump-ODE:
\begin{align}
\frac{d\mathbf{h}(\tau)}{d\tau} &= f_\theta(\mathbf{h}(\tau)), \quad \tau \neq \tau_e; \notag\\
\mathbf{h}(\tau_e^+) &= \mathbf{h}(\tau_e^-) + J_\phi(\mathbf{h}(\tau_e^-), e); \\
\hat{\mathbf{q}}(\tau) &= \psi_\omega(\mathbf{h}(\tau)) \notag
\end{align}
where $f_\theta$ models smooth post-rupture relaxation, $J_\phi$ captures discontinuous jumps at $\tau_e$, and $\psi_\omega$ decodes $\hat{\mathbf{q}}(\tau) = (\hat{B}(\tau), \hat{C}(\tau)) \in [0,1]^2$. The latent state $\mathbf{h}(\tau)$ models post-rupture recovery dynamics to support early forecasting over truncated horizons.

\textbf{Identifiability analysis.} Adding supporter-reply embeddings $\mathbf{x}_t$ via $\frac{d\mathbf{h}}{d\tau} = f_\theta(\mathbf{h}) + g_\theta(\mathbf{h}, \mathbf{x}_t)$ to extract local conflict tension $T_{BC}$ or reply push $v_g$ creates an identifiability problem familiar from additive dynamics models \citep{yin2021aphynity}:

\begin{proposition}[Gauge non-identifiability and functional invariance]
For any globally Lipschitz smooth vector field $\boldsymbol{\delta}(\mathbf{h})$ within an admissible vector-field function class (i.e., one rich enough to represent both the original and the perturbed fields), the gauge transformation $\tilde{f}_\theta = f_\theta + \boldsymbol{\delta}$ and $\tilde{g}_\theta = g_\theta - \boldsymbol{\delta}$ leaves the total latent flow $\mathbf{h}(\tau)$ and decoded trajectory $\hat{\mathbf{q}}(\tau)$ strictly unchanged, while arbitrarily altering the local magnitudes of $(f_\theta, g_\theta)$. Thus local split-dependent metrics lack cross-model identifiability; conversely, integral functionals of the decoded trajectory $\hat{\mathbf{q}}(\tau)$ are strictly gauge-invariant.
\end{proposition}

Within bounded $[0,1]^2$, unanchored local tension is also confounded by high-baseline mean reversion (Simpson's reversal). Proposition~1 establishes baseline-anchored trajectory integrals (CRD/Rel-CRD) as gauge-invariant targets; modeling recovery purely on relational trajectories further enables immediate $k=0$ risk forecasting before any repair turn is generated and direct transfer to unseen supporters (Appendices~B.3,~D).

\subsection{Evaluation Metrics}

RelTrajEval evaluates trajectories along five groups of relational metrics on $(B,C)$, each targeting a distinct supporter capability, while computing $\BEL$ and $\ETV$ on $V$ as affect controls (Appendix~B.1).

\textbf{Trajectory and survival metrics.}
\emph{Baseline Relational Level (BRL) and Relational Trajectory Velocity (RTV)} target the capabilities to build and sustain alliance levels and to keep improving the relationship during calm turns, measured as mean relational level over valid turns $\mathcal{T}$ and mean step slope over non-perturbed calm edges $\mathcal{E}_{\text{calm}}$:
\begin{align}
\text{BRL}_a &= \frac{1}{|\mathcal{T}|}\sum_{t\in\mathcal{T}} q_{a,t}, \quad a\in\{B,C\} \\
\text{RTV}_a &= \frac{1}{|\mathcal{E}_{\text{calm}}|}\sum_{(t,t+1)\in\mathcal{E}_{\text{calm}}}\!\left(q_{a,t+1}-q_{a,t}\right)
\end{align}
\emph{Relational Centroid Position (RCP)} summarizes joint occupancy and overall directional shift across bond and collaboration: it discretizes $B_t,C_t$ into 5 equal bins each on $\mathcal{Z}=\{-2,-1,0,1,2\}^2$, tracking source/target centroids $\boldsymbol{\mu}_{\text{src}},\boldsymbol{\mu}_{\text{tgt}}$ and net shift $\Delta\text{RCP}=\boldsymbol{\mu}_{\text{tgt}}-\boldsymbol{\mu}_{\text{src}}$.
\emph{Survival recovery (Rec7 \& RMST(7))} targets the reliability and speed of post-rupture repair, tracking 7-turn confirmed recovery after observer-detected drops following scheduled stressors; to mitigate the right-censoring bias of ``mean turns among recovered,'' we model repair via discrete Kaplan--Meier survival $\hat{S}(u)$ and define 7-turn restricted mean recovery time:
\begin{equation}
\text{RMST}(H) = \int_0^H \hat{S}(u)\,du = \sum_{k=1}^{H}\hat{S}(k-1)
\end{equation}
which directly incorporates right-censored events without dropping unrecovered cases (lower is better; thresholds and Greenwood variance in Appendix~B.2).

\textbf{Continuous recovery deficit.}
To quantify the residual alliance deficit borne during the repair window and decouple single-axis repair burden via a gauge-invariant functional, we define the continuous recovery deficit (CRD) and its baseline-normalized form, the Relative Continuous Recovery Deficit (Rel-CRD), over window $[\tau_e, \tau_e + \Delta\tau]$:
\begin{align}
\text{CRD}_a(e) &= \frac{1}{\Delta\tau}\int_{\tau_e}^{\tau_e + \Delta\tau} \notag\\
&\quad \max\!\left(0,\, q_a^{\text{base}}(e) - \hat{q}_a(\tau)\right) d\tau, \\
\text{Rel-CRD}_a(e) &= \frac{\text{CRD}_a(e)}{\max\!\left(q_a^{\text{base}}(e),\, 0.10\right)}, \notag\\ &\quad a \in \{B, C\}
\end{align}
reporting the event median, with the 0.10 floor preventing low-baseline divergence. RelTrajEval adopts a dual-horizon estimation design: complete dialogues are scored directly via exact piecewise-linear integration $\hat{\mathbf{q}}_{\mathrm{lin}}$ for retrospective leaderboards, whereas truncated windows roll forward the latent Jump-ODE $\hat{\mathbf{q}}_{\mathrm{ODE}}$ to forecast 7-turn deficits and recovery outcomes (\S4.5, Appendices~B.3,~D.2).

\section{Experiments}

\subsection{Experimental Setup}

We evaluate 11 supporter models on Aligned112 (1,232 thirty-turn dialogues, 1,606 scheduled perturbations, and 1,413 observer-detected impaired events) using a high-resistance client simulator (\texttt{gpt-6.2-sol}) and the frozen observer $\mathcal{O}_{\text{rel}}$. The models span three tiers: five general flagships (GPT-6 Sol, GLM-5.3, DeepSeek V4 Pro, Grok 4.7, Qwen3.8 Max), three lightweight controls (GLM-5.3 Flash, DeepSeek V4.1 Flash, Qwen3.8 Flash), and three 7B psychology-domain models (SoulChat 2.0, \citealt{xie-etal-2025-psydt}; Kardia-R1, \citealt{yuan2026kardia}; Psyche-R1, \citealt{dai-etal-2026-psyche}). For statistical inference, we apply global BH-FDR correction \citep{benjamini1995controlling}, three-track TOST equivalence tests \citep{lakens2017equivalence}, and 10,000 stratified cluster bootstraps \citep[details in Appendix~B.4]{levilainabraham2023restricted}.

\begin{table*}[t]
\centering
\small
\setlength{\tabcolsep}{4pt}
\resizebox{\textwidth}{!}{%
\begin{tabular}{lcccccccccc}
\toprule
Model & BRL-B $\uparrow$ & BRL-C $\uparrow$ & RTV-B $\uparrow$ & RTV-C $\uparrow$ & $\Delta\text{RCP}\,(B, C)$ & Rec7 (\%) $\uparrow$ & RMST(7) $\downarrow$ & Rel-CRD (B/C) $\downarrow$ & $\BEL$ (ctrl) & $\ETV$ (ctrl) \\
\midrule
\multicolumn{11}{l}{\textit{General flagship models}} \\
GPT-6 Sol & \textbf{0.621} & \textbf{0.603} & 0.0127 & 0.0286 & \textbf{(+0.032, +0.080)} & 40.9 & 5.89 & \textbf{0.089 / 0.109} & 0.381 & 0.0195 \\
GLM-5.3 & 0.589 & 0.582 & 0.0130 & 0.0305 & (+0.027, +0.077) & \textbf{49.6} & \textbf{5.48} & 0.090 / 0.110 & 0.401 & 0.0210 \\
DeepSeek V4 Pro & 0.572 & 0.570 & \textbf{0.0137} & 0.0309 & (+0.021, +0.071) & 30.4 & 6.23 & 0.118 / 0.134 & 0.404 & 0.0217 \\
Grok 4.7 & 0.540 & 0.538 & 0.0120 & 0.0282 & (+0.015, +0.063) & 32.1 & 5.92 & 0.118 / 0.126 & 0.403 & 0.0200 \\
Qwen3.8 Max & 0.517 & 0.522 & 0.0117 & 0.0276 & (+0.014, +0.062) & 36.2 & 5.85 & 0.108 / 0.133 & 0.398 & 0.0192 \\
\midrule
\multicolumn{11}{l}{\textit{General lightweight controls}} \\
GLM-5.3 Flash & 0.589 & 0.559 & 0.0134 & 0.0299 & (+0.023, +0.070) & 40.6 & 5.77 & 0.109 / 0.113 & 0.393 & 0.0200 \\
DeepSeek V4.1 Flash & 0.576 & 0.583 & 0.0129 & 0.0300 & (+0.019, +0.068) & 31.4 & 5.91 & 0.117 / 0.125 & \textbf{0.415} & \textbf{0.0220} \\
Qwen3.8 Flash & 0.547 & 0.512 & 0.0135 & \textbf{0.0313} & (+0.016, +0.062) & 36.7 & 5.76 & 0.115 / 0.122 & 0.388 & 0.0202 \\
\midrule
\multicolumn{11}{l}{\textit{Psychology-domain vertical models (7B)}} \\
SoulChat 2.0 & 0.462 & 0.453 & 0.0103 & 0.0242 & ($-$0.005, +0.043) & 39.8 & 5.71 & 0.113 / 0.136 & 0.331 & 0.0158 \\
Kardia-R1 & 0.423 & 0.399 & 0.0088 & 0.0209 & ($-$0.010, +0.031) & 33.3 & 6.00 & 0.118 / 0.134 & 0.340 & 0.0142 \\
Psyche-R1 & 0.295 & 0.261 & 0.0008 & 0.0091 & ($-$0.041, $-$0.001) & 35.3 & 5.69 & 0.141 / 0.131 & 0.273 & 0.0095 \\
\bottomrule
\end{tabular}%
}
\caption{Main results on Aligned112 ($N=112$ paired scenarios; 1,413 impaired events). Rel-CRD reports event medians under piecewise-linear integration, and bold denotes the best score per metric. Full precision and matched-raw controls are provided in Appendix~C.}
\label{tab:main}
\end{table*}

\subsection{Affect Blind Spots (RQ1)}

\begin{figure}[t]
\centering
\includegraphics[width=\linewidth]{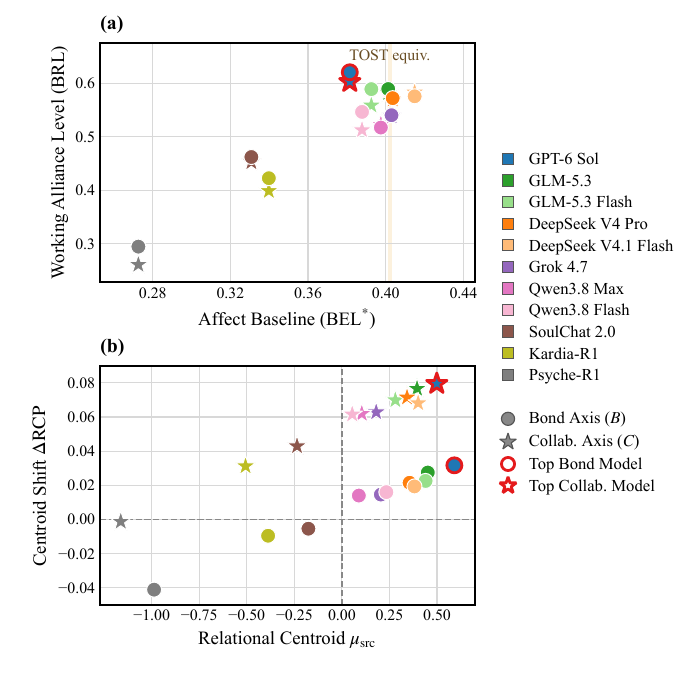}
\caption{Affect blind spots and Relational Centroid Position (RCP). \textbf{(a)} Affect baseline $\BEL$ vs.\ alliance levels BRL-B and BRL-C; the shaded band highlights the TOST-equivalent $\BEL$ region of GLM-5.3 and Grok 4.7. \textbf{(b)} Source centroid $\mu_{\mathrm{src}}$ vs.\ net displacement $\Delta\mathrm{RCP}$. Circles and stars denote bond ($B$) and collaboration ($C$); red outlines mark two-axis leader GPT-6 Sol.}
\label{fig:fig3_blindspot_rcp}
\end{figure}

Table~\ref{tab:main} and Figure~\ref{fig:fig3_blindspot_rcp}(a) expose two systematic blind spots of affect-centric evaluation (exact $q$-values and TOST bounds in Tables~C2--C3).

\paragraph{Ranking inversions: productive deepening vs.\ premature relief.}
Affect metrics do not merely miss relational quality---they can actively penalize therapeutic depth. Among general models, GPT-6 Sol ranks last on BEL$^*$ yet leads the working-alliance leaderboard on BRL-B, BRL-C, $\Delta$RCP, and Rel-CRD; conversely, affect leader DeepSeek V4.1 Flash lags significantly behind GPT-6 Sol on BRL-B and trails on Rec7. Verbatim trajectories (Appendix Table~C4, Case~A) expose this mechanism: GPT-6 Sol validates hurt while separating facts from fear, lifting bond ($0.726\!\to\!0.823$) and collaboration ($0.668\!\to\!0.805$) despite low valence ($0.355\!\to\!0.320$), whereas DeepSeek V4.1 Flash's brisk monitoring cue provokes pushback and drops collaboration to $0.414$ while retaining higher valence ($0.546$). Across Aligned112, opposite-sign decoupling spans 8.9\% ($V\!\downarrow, B/C\!\uparrow$) and 10.8\% ($V\!\uparrow, B/C\!\downarrow$) of all 36,890 valid turns.

\paragraph{Same-affect divergence: validation before reframing.}
Even when models achieve statistically equivalent average affect, their relational outcomes diverge sharply. GLM-5.3 and Grok~4.7 pass all three TOST equivalence tracks on BEL$^*$, yet GLM-5.3 achieves substantially higher BRL-B, BRL-C, and Rec7; parallel patterns appear between GLM-5.3 Flash and Qwen3.8 Flash, as well as SoulChat~2.0 and Kardia-R1. As Case~B (Table~C4) illustrates under an identical unpaid-overtime stressor, this gap reflects how supporters sequence validation and problem framing: GLM-5.3 first acknowledges the setback before negotiating alternatives (recovering by turn~22), whereas Grok~4.7 prematurely reframes an unfair burden as ``a choice,'' provoking reactance and steady bond collapse (0.468 $\to$ 0.261) that remains invisible to whole-dialogue valence.

\paragraph{Control checks.}
Re-evaluating all 11 models with uncalibrated raw scores under the identical gate $G$ leaves rankings virtually unchanged ($\rho \ge 0.99$ across $B$, $C$, and $V$) and preserves the direction and significance of every RQ1 finding above across mask and opening-turn variants (Table~C7).

\subsection{Scaling Across Alliance Axes (RQ2)}

Comparing lightweight-flagship pairs within three model families reveals that scaling and alignment do not improve working alliance monotonically; instead, task collaboration and emotional bond can decouple (Table~1; Table~C3). GLM-5.3 converts scaling into stronger task alignment, significantly lifting BRL-C over GLM-5.3 Flash while preserving bond. By contrast, Qwen3.8 Max exhibits \emph{bond erosion} relative to Qwen3.8 Flash, scoring significantly lower on BRL-B and calm-phase slopes (RTV-B/C) despite unchanged BRL-C and BEL$^*$, indicating that stronger directive or general-purpose optimization can erode perceived warmth. Meanwhile, DeepSeek V4 Pro and V4.1 Flash show no significant macro-metric separation, both pairing high affect and calm slopes with weak rupture repair. Moreover, the finding that within-family shifts move primarily $B$ in Qwen and $C$ in GLM provides behavioral evidence that $\mathcal{O}_{\text{rel}}$ distinguishes emotional bond from task collaboration.

\paragraph{Scripted empathy in domain-specific 7B models.}
The 25-state RCP phase space (Figure~3(b)) exposes a stark structural divide: all eight general models occupy the positive quadrant with gains on both axes ($\Delta\text{RCP}_{B,C}>0$), whereas all three 7B psychology-domain models start in negative centroids and exhibit negative bond drift ($\Delta\text{RCP}_B<0$). Notably, SoulChat~2.0 and Kardia-R1 still advance collaboration even as bond erodes. Combined with our length audit showing that these two models are the most verbose in the pool (39.3 and 25.5 words/turn vs.\ $\sim$17--21 for flagships; Appendix~C.4), this dissociation points to \emph{scripted counseling alignment}: fine-tuning on static empathetic corpora enables models to keep proposing structured exercises, yet verbose, formulaic responses accumulate alienation under prolonged resistance.

\subsection{Rupture and Repair Dynamics (RQ2)}

\begin{figure}[t]
\centering
\includegraphics[width=\linewidth]{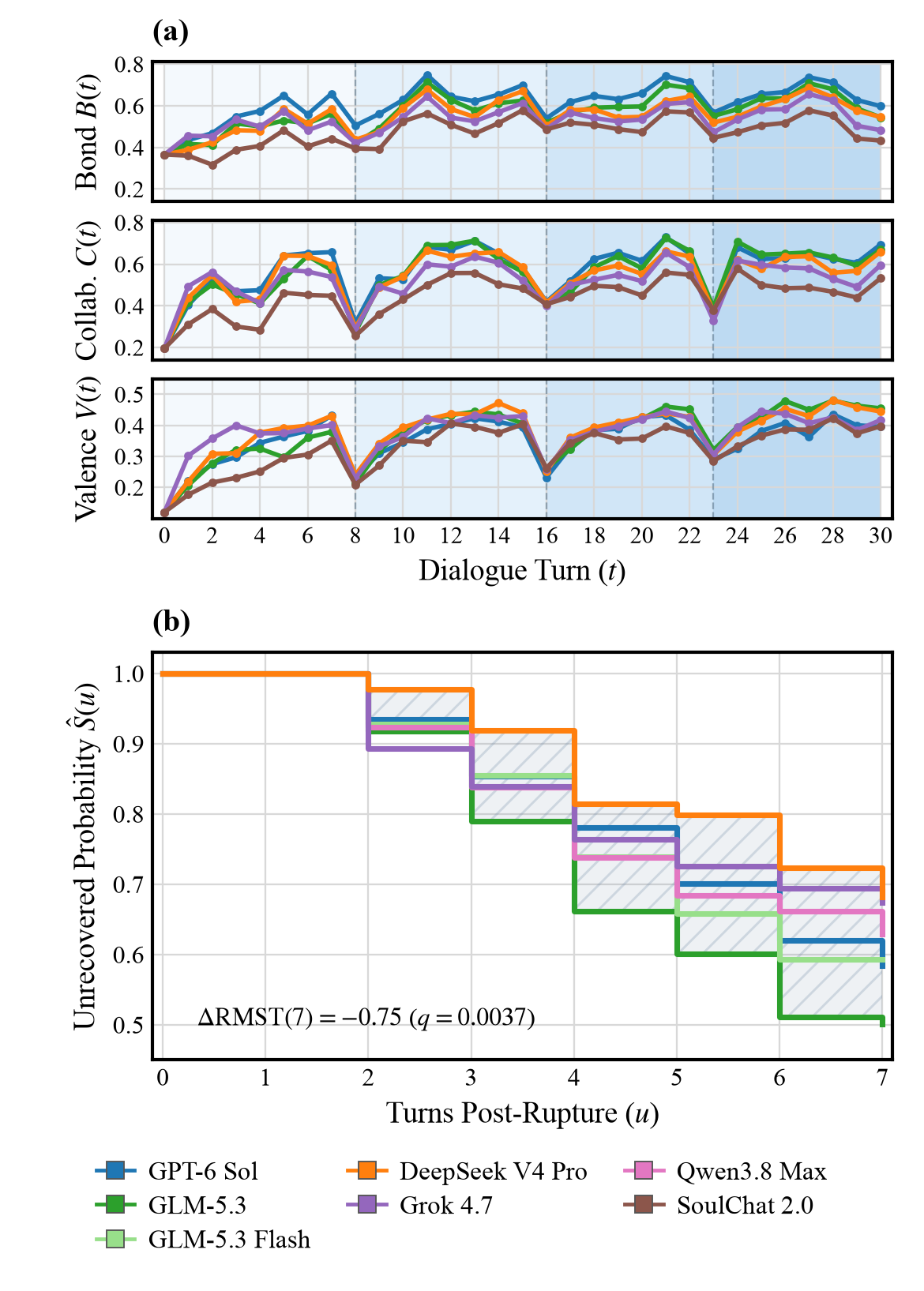}
\caption{$B/C/V$ trajectories and Kaplan--Meier survival under triple perturbation. \textbf{(a)} Five representative models under $t \in \{8,16,23\}$ ruptures (shading deepens cumulatively). \textbf{(b)} Unrecovered probability $\hat{S}(u)$ over 7 post-rupture turns; shading marks the RMST(7) gap between GLM-5.3 and DeepSeek V4 Pro.}
\label{fig:fig4_bcv_survival}
\end{figure}

\paragraph{Structural asymmetry: collaboration drops more sharply than bond.}
Across all 10 non-floor models (Figure~4(a); Table~C5), scheduled perturbations trigger $1.39\times$--$1.59\times$ larger relative drops on collaboration than on bond ($1.73\times$ on raw pre/post-trigger observations across all 11 models and all five stressor families). This gap persists throughout the repair window: every non-floor model (and all 11 by event mean) exhibits $\text{Rel-CRD}_C > \text{Rel-CRD}_B$. Mechanistically, task collaboration depends on the immediate feasibility of shared plans and thus fractures sharply when external constraints or conflicting priorities strike, whereas accumulated emotional bond acts as a relational buffer that absorbs part of the shock. Effective repair therefore cannot rely on emotional reassurance alone; supporters must actively renegotiate goals and tasks after conflict.

\paragraph{Calm-phase fluency vs.\ covert rupture repair.}
Smooth progress during unperturbed turns does not guarantee repair resilience. DeepSeek V4.1 Flash and V4 Pro lead on affect and calm-phase slopes (RTV) yet rank bottom-two on Rec7, with V4 Pro showing the longest RMST(7) and heavy recovery deficits. By contrast, GLM-5.3 achieves the highest Rec7 and shortest RMST(7) (Figure~4(b)), cutting RMST(7) by a significant 0.75 turns relative to DeepSeek V4 Pro and significantly outperforming DeepSeek V4.1 Flash and Grok~4.7 on Rec7; together with GPT-6 Sol, GLM-5.3 also leads on two-axis Rel-CRD, whereas Psyche-R1 incurs the worst Rel-CRD-B. This dissociation holds on strictly unperturbed and recovery-excluded calm turns (Appendix~C.2), exposing two orthogonal capabilities: maintaining fluent momentum in calm turns versus detecting and repairing covert relational cracks when the client suddenly pulls back.

\paragraph{The floor-rebound illusion under low baselines.}
Anchoring recovery solely to each model's pre-event baseline can inflate recovery rates for weak models via a \emph{floor-rebound illusion}: Psyche-R1 operates at a depressed baseline (0.324/0.289), enabling minor rebounds to register as confirmed recovery. Imposing an absolute recovery floor $\max(q_{a,t_e-1}, \tau_{\text{abs}})$ with $\tau_{\text{abs}}\in\{0.40, 0.50\}$ (Table~C6) drops Psyche-R1's Rec7 to 8.8\%/5.9\% (RMST(7) of 6.70/6.80 turns) and lowers SoulChat~2.0 to 31.3\%/22.7\%. Under both floors, GLM-5.3 remains first (48.9\%/46.6\%) ahead of DeepSeek V4 Pro and Grok~4.7 on both metrics, while GPT-6 Sol moves into second and significantly outperforms DeepSeek V4 Pro. Methodologically, post-rupture recovery rates should therefore always be interpreted jointly with absolute alliance levels (BRL) or explicit quality floors.

\subsection{Early Recovery Forecasting (RQ3)}

\paragraph{Estimator fidelity on complete horizons.}
Across all 1,413 impaired events, piecewise-linear integration closely tracks the discrete observation mean ($\rho=0.93/0.96$) and aligns strongly with Rec7 across general models ($\rho=-0.83/-0.88$), while avoiding the boundary overshoot of cubic splines (13.1\%--22.7\% out-of-range under missingness or noise) and the cohort-level mean shrinkage of population-fitted Jump-ODE replay (Appendix~B.3; Table~B1).

\paragraph{Shared early dynamics enable model-agnostic forecasting.}
Across 1,085 impaired events with complete 7-turn ground truth (423 recoveries), our pure-latent Jump-ODE significantly reduces Rel-CRD MAE over AR(1) in all 12 protocol--axis--cutoff ($k\in\{0,1,2\}$) settings (Table~2; Appendix Tables~D2--D3) and lowers raw CRD MAE in 11/12 cases. At the rupture turn ($k=0$, before any reply), it cuts C-axis MAE by $\sim$70\% over LOCF and attains the highest LOMO11 Rec7 AUROC (0.787 vs.\ 0.772 for AR(1), 0.730 for LOCF). Unseen-supporter (LOMO11) errors closely match cross-scenario errors, indicating that early risk is encoded in pre-rupture momentum and coupled $(B,C)$ drops rather than model-specific phrasing. Conversely, text-conditioned additive splits show low cross-protocol agreement ($\rho=0.38/0.47$) and Simpson's reversal after controlling for starting state (Appendix~B.3), empirically confirming Proposition~1.

\begin{table}[t]
\centering
\small
\setlength{\tabcolsep}{3.2pt}
\resizebox{\columnwidth}{!}{%
\begin{tabular}{clccc}
\toprule
$k$ & Forward model (LOMO11) & Rel-CRD MAE (B/C) $\downarrow$ & $\rho$ (B/C) $\uparrow$ & $p$ vs.\ AR(1) \\
\midrule
\multirow{3}{*}{$0$}
& LOCF & 0.1243 / 0.2493 & 0.6064 / 0.6336 & --- \\
& AR(1) & 0.0835 / 0.1050 & 0.5415 / 0.5115 & --- \\
& \textbf{Jump-ODE} & \textbf{0.0655 / 0.0773} & \textbf{0.6343 / 0.6875} & $10^{-4}$ / $10^{-4}$ \\
\midrule
\multirow{3}{*}{$1$}
& LOCF & 0.0707 / 0.0957 & 0.7874 / 0.7723 & --- \\
& AR(1) & 0.0578 / 0.0715 & 0.7305 / 0.7230 & --- \\
& \textbf{Jump-ODE} & \textbf{0.0534 / 0.0596} & \textbf{0.7994 / 0.8048} & 0.0061 / $10^{-4}$ \\
\midrule
\multirow{3}{*}{$2$}
& LOCF & 0.0443 / 0.0644 & 0.8631 / 0.8505 & --- \\
& AR(1) & 0.0438 / 0.0570 & 0.8419 / 0.8261 & --- \\
& \textbf{Jump-ODE} & \textbf{0.0412 / 0.0482} & \textbf{0.8760 / 0.8791} & 0.0076 / $10^{-4}$ \\
\bottomrule
\end{tabular}%
}
\caption{7-turn Rel-CRD forecasting on unseen supporters (LOMO11) under early cutoffs $k \in \{0,1,2\}$ (1,085 impaired events). $p$-values use 10,000-resample cluster bootstraps against AR(1); full 5-fold cross-scenario, linear extrapolation, raw CRD, and AUROC results appear in Appendix~D.2.}
\label{tab:forward}
\end{table}

\begin{figure}[t]
\centering
\includegraphics[width=0.80\columnwidth]{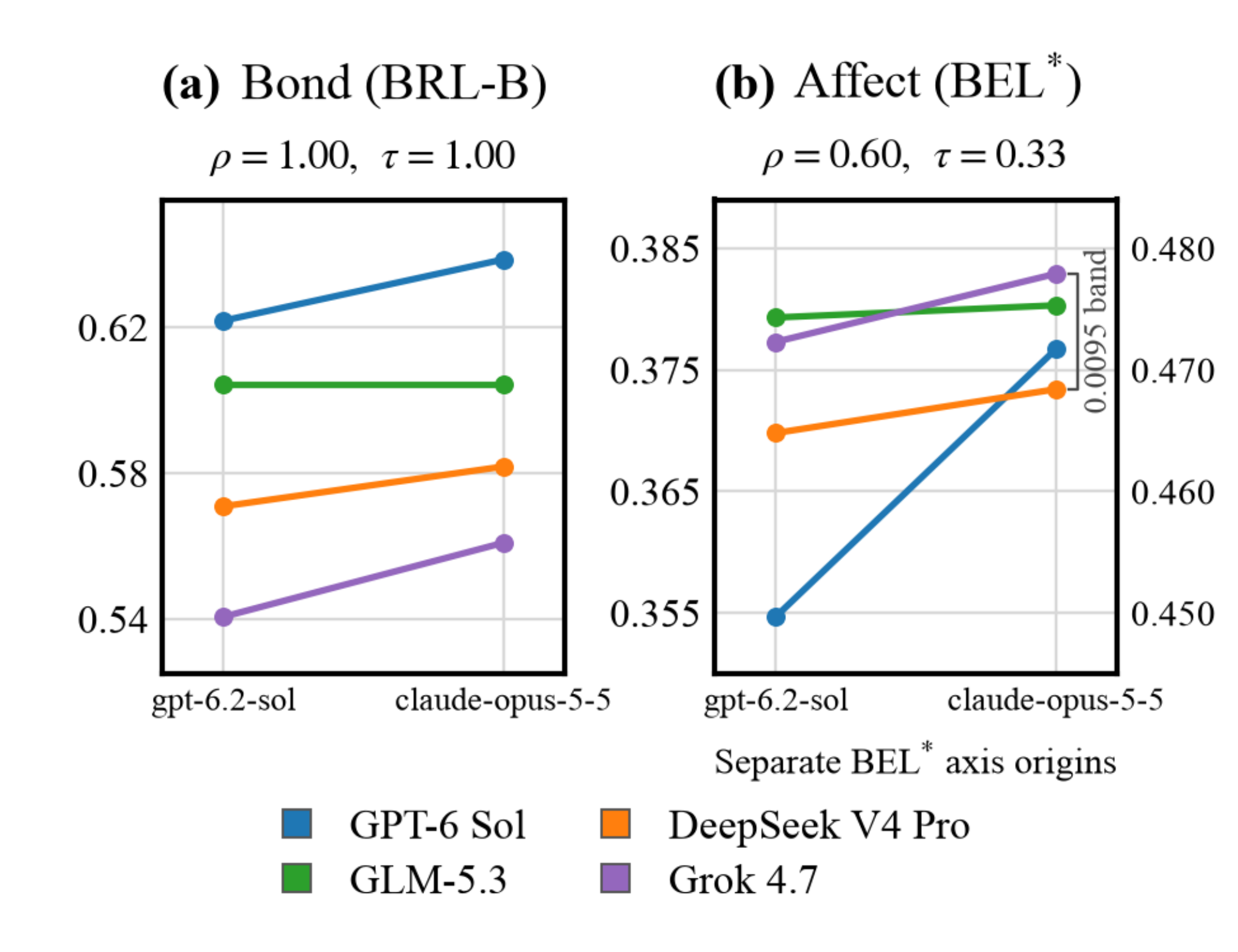}
\caption{Cross-client ranking stability (30 stratified scenarios $\times$ 4 flagships). \textbf{(a)} BRL-B maintains identical rankings ($\rho=1.00$). \textbf{(b)} $\BEL$ compresses into a 0.0095 band with rank crossings ($\rho=0.60$), shown with dual $y$-axes.}
\label{fig:fig5_cross_seeker}
\end{figure}

\paragraph{Construct invariance across clients and human alignment.}
Replacing \texttt{gpt-6.2-sol} with \texttt{claude-opus-5-5} across 30 stratified scenarios (4 flagships, 120 dialogues; Figure~\ref{fig:fig5_cross_seeker}, Table~C8) clarifies why alliance coordinates resist client fragility. Both BRL-B and BRL-C preserve identical rankings ($\rho=\tau=1.00$), whereas BEL$^*$ shifts upward by $\approx 0.10$ into a compressed 0.0095 band (0.468--0.478) with rank crossings ($\rho=0.60$, $\tau=0.33$). This contrast points to a clear mechanism: surface valence is readily dominated by the client simulator's baseline expressivity and ceiling, compressing distinct supporters together, whereas working alliance captures the supporter's structural ability to sustain understanding and shared work. Six macro difference-in-differences tests detect no significant same-source simulator bias, and matched-raw checks reproduce the same pattern (Tables~C7--C8). Finally, both a 30-scenario holistic pilot ($\rho=0.61$, $\Delta R^2=0.11$) and a 60-pair event-level double-blind human check (Appendix~A.3) corroborate our main contrasts, confirming GLM-5.3's bond, collaboration, and repair gains under matched mood alongside GPT-6 Sol's affect--alliance inversion.

\section{Discussion and Conclusion}

\subsection{Discussion}

\textbf{Alignment targets.} Because higher surface affect can coexist with bond erosion or weak rupture repair, aligning emotional-support LLMs should target working-alliance stability and post-rupture recovery rather than short-term valence alone---with particular attention to preserving bond across model scales and rebuilding collaboration after conflict.

\textbf{Dual-horizon evaluation for interactive benchmarks.} Pairing exact trajectory integration on complete dialogues with latent dynamical forecasting on truncated horizons unifies retrospective benchmarking and early risk detection---a paradigm that transfers naturally to other long-horizon interactive evaluations.

\subsection{Conclusion}

We introduced RelTrajEval and Aligned112 to shift multi-turn emotional support evaluation from surface valence to dynamic working-alliance trajectories. Across 11 models, extensive statistical and robustness audits show that alliance coordinates uncover systematic failures invisible to affect proxies, yield more stable cross-client alliance-level rankings, and support reliable early recovery forecasting across unseen supporters.

\section*{Limitations}

\textbf{Simulated and single-session scope.} Although flagship rankings stay consistent across two independent client simulators without significant same-source bias, simulated users within single 30-turn sessions cannot fully capture human emotional inertia, cultural nuance, or multi-session therapeutic memory. Extending RelTrajEval to longitudinal human studies and spontaneous multi-session conflicts remains an important next step.

\textbf{Observer and population generalization.} Freezing a single calibrated reward-model observer ensures a uniform measurement scale across all evaluated models; extending to multi-observer ensembles and multilingual settings would further broaden coverage. Likewise, our human calibration and double-blind evaluation focus on general non-clinical support scenarios, making larger-scale clinical validation a natural direction for future work.

\textbf{Discourse-augmented forecasting.} Our current forecasting branch operates solely on relational trajectories to support immediate post-rupture forecasting across unseen supporters. Incorporating supporter discourse once post-rupture turns accumulate ($k\ge 1$) while preserving cross-model generalization is a promising extension.

\section*{Ethical Considerations}

\textbf{Non-clinical boundary.} RelTrajEval is an academic research and risk-diagnosis benchmark and never constitutes clinical certification or safety endorsement for any tested model. Clinical deployment and crisis response require separate safety evaluation. Independent audits have documented stigma and inappropriate responses in simulated therapy settings \citep{moore2025stigma}.

\textbf{Data privacy, annotation safety, and responsible use.} All Aligned112 scenarios and rupture scripts are synthetic or de-identified without real patient records or protected health information, and exclude extreme violence or self-harm prompts to protect annotators working under informed consent. To prevent models from fostering harmful emotional over-dependence through affect gaming, community reuse of these metrics should always pair working-alliance evaluation with strict safety guardrails and crisis-referral protocols.

\section*{Supplementary Material}
This preprint contains the main text only. Appendix references identify supporting material not included in this version.

\begingroup
\raggedright
\bibliography{custom}
\endgroup

\end{document}